\documentclass[conference]{IEEEtran}
\IEEEoverridecommandlockouts

\usepackage{cite}
\usepackage{amsmath,amssymb,amsfonts}
\usepackage{algorithmic}
\usepackage{graphicx}
\usepackage{textcomp}
\usepackage{xcolor}
\def\BibTeX{{\rm B\kern-.05em{\sc i\kern-.025em b}\kern-.08em
    T\kern-.1667em\lower.7ex\hbox{E}\kern-.125emX}}

    \usepackage{pgfplots}
\pgfplotsset{compat=1.18}
\usepackage{enumitem}

\usepackage{fancyhdr}

\fancypagestyle{arxivnotice}{%
  \fancyhf{}

  \fancyfoot[C]{%
    \parbox{\textwidth}{%
      \centering\footnotesize
     * Dimitrios Chiotis: Queen Mary University of London,
      London, United Kingdom.
      \texttt{d.chiotis@qmul.ac.uk}\\

     ** Matina Trachana: Independent Researcher,
      London, United Kingdom.
      \texttt{mtrachana@outlook.com}
    }%
  }%
}

\fancypagestyle{arxiv-notice}{%
  \fancyhf{} 
  \fancyfoot[C]{\parbox{\textwidth}{\footnotesize This work has been submitted to the IEEE for possible publication. Copyright may be transferred without notice, after which this version may no longer be accessible.}}
}

\begin{document}

\title{An Empirical Case Study of Human-AI Workflow in Mathematics Lecture Preparation}

\author{
    \IEEEauthorblockN{Dimitrios Chiotis*}
    \IEEEauthorblockA{
        London, United Kingdom\\
        d.chiotis@qmul.ac.uk
    }
    \and
    \IEEEauthorblockN{Matina Trachana**}
    \IEEEauthorblockA{
        London, United Kingdom\\
        mtrachana@outlook.com
    }
}

\maketitle

\thispagestyle{arxiv-notice}


\begin{abstract}
Generative artificial intelligence (GenAI) offers opportunities
to support educators in developing digital teaching materials,
but converting handwritten mathematical notes into lecture
presentations requires human review. This paper investigates
a human-AI workflow for producing LaTeX Beamer presentations
across six lectures comprising 18 hours of teaching material. A retrospective case study examines differences between initial
and final source files, supported by preserved lecturer-GenAI
conversations. Recorded interventions are classified into
mathematical, pedagogical, visual and technical categories.
The analysis identified 174 unique interventions receiving
220 overlapping category assignments. Pedagogical, visual and
mathematical interventions occurred at comparable frequencies,
with fewer technical adjustments. Of 46 interventions assigned
two categories, 45 combined mathematical and pedagogical
purposes. The conversations illustrate iterative prompting
and lecturer review. The study contributes a four-category taxonomy for classifying
revisions and a proposed framework for lecturer review of
GenAI-generated presentations. The findings describe the
lecturer's role in adapting content for teaching while retaining
responsibility for the final material.

\end{abstract}



\section{Introduction}

%
%
%

%
%

%
%
%

%

%

%


Generative artificial intelligence (GenAI) is increasingly being explored as a tool for supporting the creation, transformation and organization of educational and technical content. Large language models (LLMs) can generate explanations, reorganize information and produce structured documents, offering potential opportunities to support the preparation of university teaching materials \cite{ogunleye2024systematic}. However, their application to higher-education mathematics presents challenges, as mathematical content requires precision in notation, logical reasoning, derivations and conceptual interpretation. In this context, the usefulness of GenAI depends also on the extent to which its outputs can be critically evaluated and refined.

Recent research has begun to investigate the use and implications of GenAI in university mathematics, including mathematical modeling, mathematical reasoning and human-AI interaction in mathematical activity \cite{borba2026collectives}. 

Iannone et al. \cite{iannone2025researchagenda} explored research priorities relating to GenAI in undergraduate mathematics, identifying questions concerning both students' and teachers' interactions with these technologies. Their work provides a broader perspective on the emerging research agenda for GenAI in university mathematics. Nevertheless, the specific use of GenAI by lecturers to transform existing mathematical lecture material into digital presentations remains comparatively underexplored.

\subsection{Related Work}

%
%
%
%
%
%
%

Research on GenAI in higher-education mathematics has explored mathematical reasoning, problem-solving, modeling and human-AI interaction \cite{llm_university_mathematics_2025,borba2026collectives, yoon2024students}. 


Although LLMs can support mathematical exploration and explanation, Rizos and Gkrekas \cite{llm_university_mathematics_2025} stress that human supervision remains important for maintaining the accuracy and depth of mathematical work, as AI cannot fully substitute for human intuition and problem-solving approaches.


Digital presentation tools also play an important role in how mathematical content is visually structured and delivered in university lectures. Examining tablet-based mathematics instruction, Chiotis  \cite{chiotis2026tablet} provides empirical evidence that clear presentation and step-by-step exposition of handwritten content support student comprehension and active engagement. Achieving this level of visual clarity when converting existing lecture material into digital slides, however, introduces representational and technical challenges. Truong et al. \cite{truong2024survey} discuss the challenges involved in recognizing handwritten mathematical expressions and converting them into digital representations, while benchmarks such as TeXpert examine the capabilities and limitations of LLMs in generating LaTeX code \cite{kale2025texpert}.

Educator-in-the-loop approaches have also been explored in AI-assisted development of educational materials. Das et al. \cite{das2025educator} present an educator-in-the-loop workflow for AI-assisted LaTeX development of technical lecture materials in engineering education. 

The present study complements this work by analyzing lecturer
revisions to GenAI-generated Beamer presentations using a
four-category taxonomy: mathematical, pedagogical, visual and
technical. The analysis draws on LaTeX source-file comparisons
and preserved lecturer-GenAI interactions.

\subsection{Research Gap and Contribution}

The transformation of mathematics lecture material into presentation-ready digital resources involves challenges extending beyond mathematical correctness. Mathematical expressions should be accurately encoded into valid markup \cite{truong2024survey,kale2025texpert} and explanations should preserve the pedagogical meaning \cite{das2025educator}. Furthermore, generating LaTeX-based presentations introduces technical considerations associated with syntax, document structure, formatting and compilation \cite{kale2025texpert,das2025educator}. Addressing these challenges requires the lecturer to actively evaluate, modify and refine GenAI-generated content, highlighting the importance of an educator-in-the-loop approach throughout the development process \cite{das2025educator,llm_university_mathematics_2025}.

Although recent research has explored GenAI in university mathematics, including mathematical modeling, reasoning and human-AI interaction \cite{llm_university_mathematics_2025,borba2026collectives, yoon2024students}, comparatively little empirical attention has been given to the lecturer's use of GenAI to transform existing mathematics lecture material into presentation-ready digital resources. While research on mathematical expression recognition \cite{truong2024survey} and LaTeX generation \cite{kale2025texpert} addresses aspects of the technical transformation of mathematical content, these perspectives do not fully capture the range of interventions involved in an actual lecturer-GenAI workflow. In particular, the nature and distribution of human interventions across mathematical, pedagogical, visual presentation and technical dimensions remain insufficiently characterized in the context of university mathematics lecture development.

The present paper addresses this gap through a retrospective case study of a university mathematics lecturer's use of GenAI to transform existing lecture material corresponding to approximately 18 hours of teaching into LaTeX Beamer presentations. The analysis draws primarily on comparisons between initial
and final LaTeX source files, supported by preserved
lecturer-GenAI conversations, as detailed in the methodology. Within an educator-in-the-loop context, the study identifies
and analyzes recorded revisions using a four-category taxonomy:
mathematical, pedagogical, visual and technical. By characterizing
these revisions and examining selected lecturer-GenAI exchanges,
the study provides insights into the role of human expertise
in preparing mathematical presentations. It also proposes
a framework for lecturer review based on the taxonomy.

\section{Workflow and Methodology}
The study considered six mathematical lectures, each comprising three hours of teaching material (18 hours in total). The handwritten lecture notes prepared for the lectures, containing mathematical definitions, equations, derivations and worked examples, provided the mathematical content and intended teaching sequence. GenAI was used to convert these notes into editable LaTeX Beamer presentations.

The lecturer reviewed and refined the generated slides through additional GenAI interactions and direct local LaTeX file editing. Interventions addressed mathematical correctness, pedagogical suitability, visual quality and technical functionality. Refinements included adding worked examples, progressive answer reveals, phantom elements and graphical illustrations. This iterative  process was followed across all six lectures, with the lecturer retaining responsibility for the final teaching materials.

%
%
%

%



\subsection{Study Design and Data}

A retrospective comparative case-study approach was adopted
across the six lectures. The dataset comprised the original
handwritten notes, initial GenAI-generated Beamer files, final
presentations used in teaching, and preserved human-GenAI conversations.
Human interventions were identified primarily by comparing
the initial and final LaTeX source files using Python's
\texttt{difflib}, which highlighted LaTeX additions, deletions and
replacements. The differences were examined to identify distinct revisions,
excluding changes caused solely by file restructuring or
extraction artifacts. The interventions were recorded in
a ledger for further analysis. 

The presentations and interactions used ChatGPT-6.1 Sol
in Light and Medium models. The preserved conversations were also examined to identify
the lecturer's instructions, requests for revision and mathematical questions
about the GenAI-generated material. Selected exchanges were used
to illustrate iterative prompting and the lecturer's review
of mathematical content, teaching arrangements and technical
issues. This qualitative examination complemented the source-file
comparisons. Prompts were not counted as separate interventions.

\subsection{Classification of Human Interventions}

\begin{figure*}[t]
    \centering
    \includegraphics[width=0.6\textwidth]{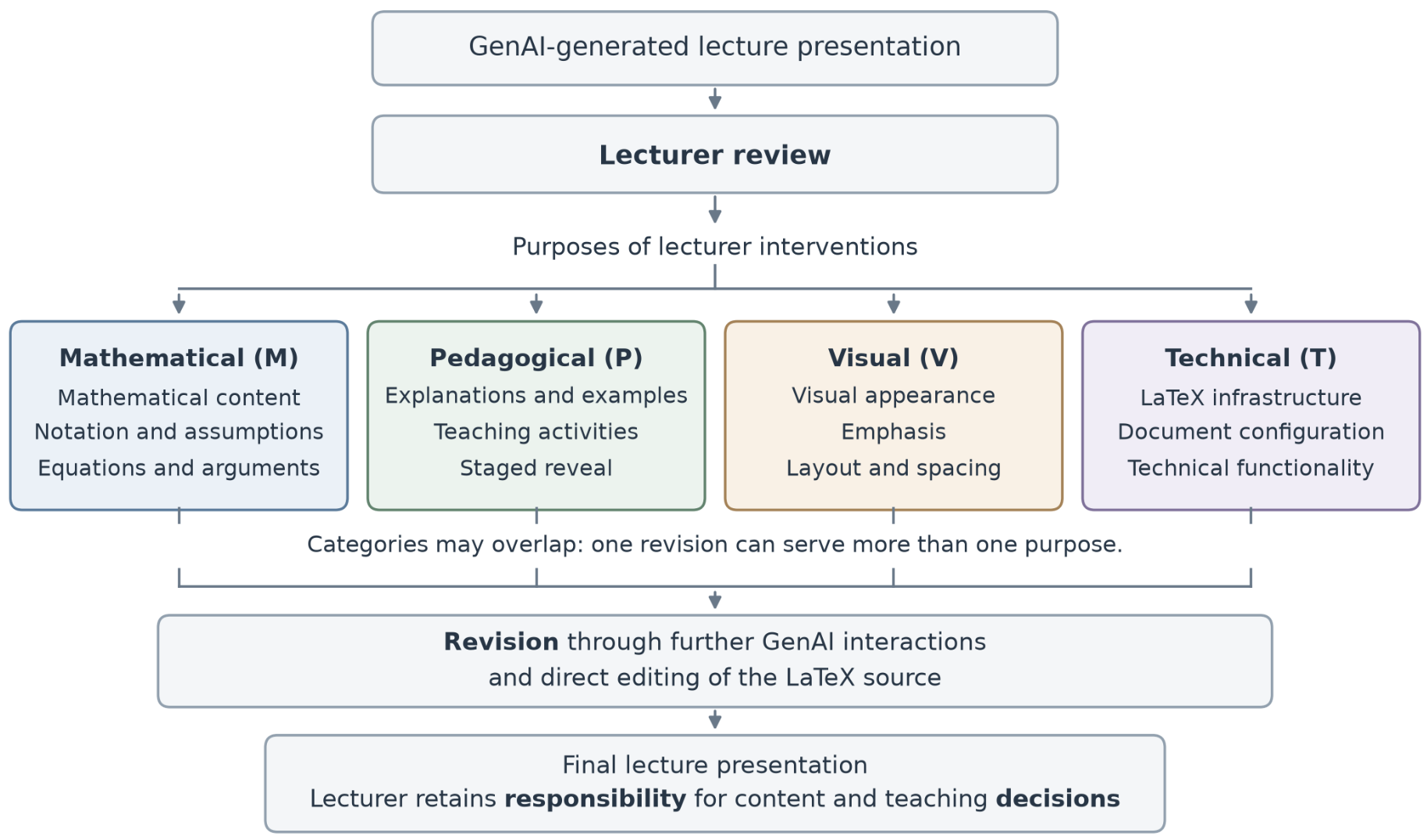}
      \caption{Proposed framework for lecturer review of
GenAI-generated lecture presentations, incorporating
the four-category intervention taxonomy.}
    \label{fig:tax}
\end{figure*}

A four-category taxonomy (Fig.~\ref{fig:tax}) was developed to classify the interventions according to their purpose: \begin{enumerate}[label=(\alph*)]
    \item 
mathematical (M), covering changes to mathematical content, notation and arguments, 
\item pedagogical (P), covering explanations, worked examples, teaching activities and progressive disclosure, \item visual presentation (V), covering visual appearance, highlighting and layout, \item and technical (T), covering LaTeX infrastructure, configuration and functionality. \end{enumerate}

Each distinct change was counted as one intervention, irrespective
of the number of lines affected. Separate changes within the same
slide were counted individually. Changes serving more than one
purpose were assigned to multiple categories, but counted only once
in the total number of interventions. An added frame was counted
as one intervention, with separate counts for any added pauses
or reveal specifications.

The proposed framework in Fig.~\ref{fig:tax} incorporates
these categories into lecturer review and revision of
GenAI-generated presentations.

\section{Results and Discussion}
\subsection{Nature of the Recorded Interventions}

Mathematical interventions involved changes to equations,
notation, assumptions and arguments. These included adding
explanations and revising  mathematical expressions and statements.
Pedagogical interventions concerned how the material was
used in teaching, such as leaving answers for classroom
completion, adding worked examples and revealing solutions
in stages.

Visual interventions addressed the appearance and
readability of the slides through changes to layout, spacing,
highlighting and wording. Technical interventions concerned
LaTeX packages and document settings, including the configuration
of handout versions.

These purposes sometimes overlapped. Removing a supplied answer
to leave a gap for classroom completion, for example, changed
both the mathematical content displayed and the way it was
presented for teaching. Such changes were counted in both the
mathematical and pedagogical categories. Mathematical
interventions therefore included teaching adaptations and
did not necessarily indicate errors in the generated material.

\subsection{Iterative Prompting and Lecturer Review}

The preserved conversations provide further context for these
interventions by showing how the lecturer's requests developed
during preparation. Initial instructions specified staged
reveal through pauses, phantom elements and emphasis.
Subsequent requests concerned illustrative examples and graphical
support for unboundedness and alternative optima.

Further exchanges addressed PDF compilation  and
questioned the use and accuracy of certain calculations. Earlier presentations also served
as references for subsequent requests, allowing the lecturer
to retain an established format.
\subsection{Distribution of Interventions}

\begin{figure}[t]
    \centering
    \includegraphics[width=1\linewidth]{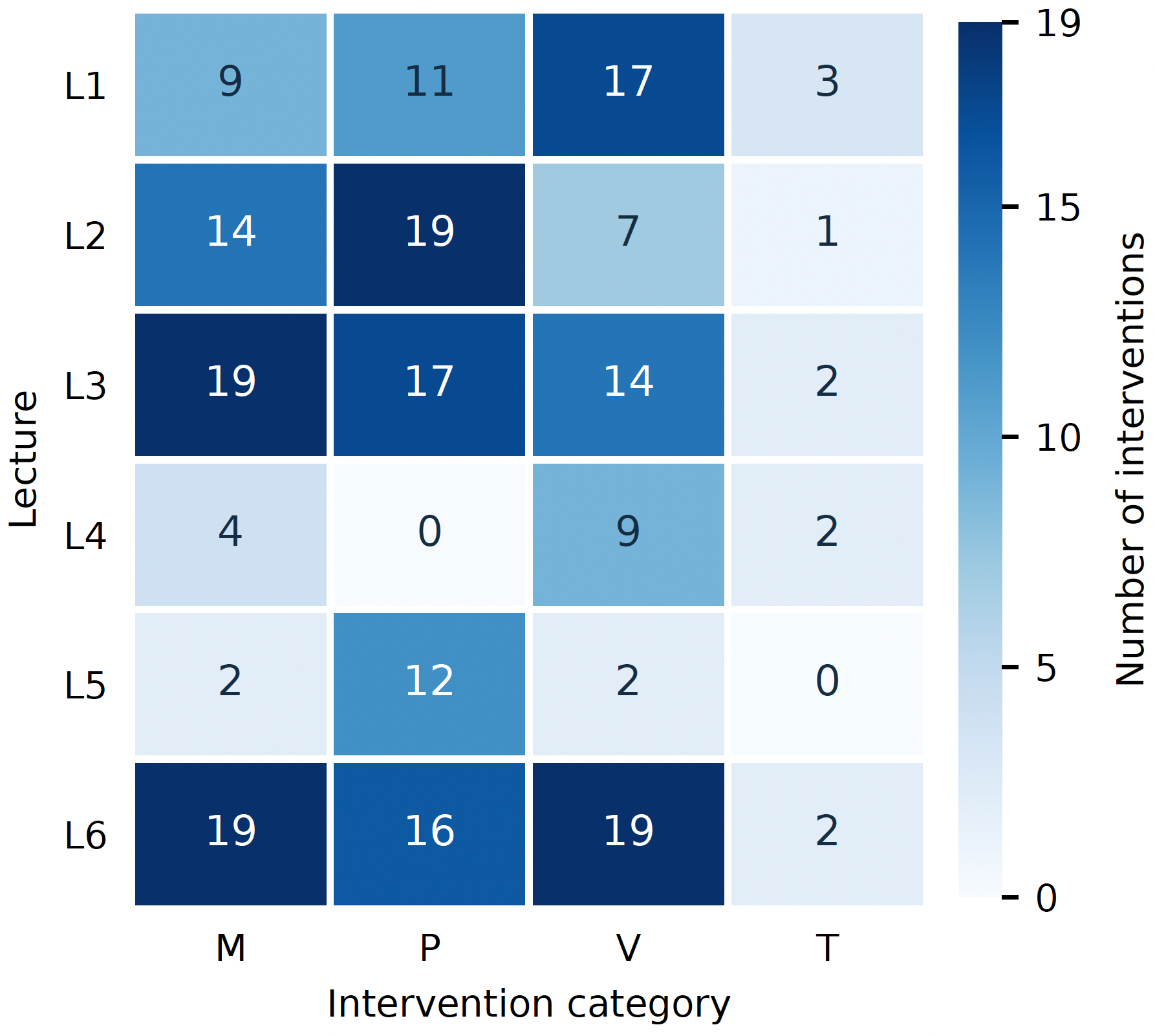}
    \caption{Intervention category counts across six lectures.
Categories may overlap.}\label{fig:intervention_heatmap}
\end{figure}

\begin{figure}[t!]
\centering
\begin{tikzpicture}
\begin{axis}[
    ybar,
    width=\columnwidth,
    height=5cm,
    bar width=20pt,
    ymin=0,
    ymax=90,
    ylabel={Number of interventions},
    symbolic x coords={M,P,V,T},
    xtick=data,
    ytick={0,20,40,60,80},
    nodes near coords,
    every node near coord/.append style={font=\small},
    tick label style={font=\small},
    label style={font=\small},
    ymajorgrids=true,
    grid style={gray!20},
    axis lines*=left,
    enlarge x limits=0.2
]
\addplot[
    fill=blue!45,
    draw=blue!65!black
] coordinates {
    (M,67)
    (P,75)
    (V,68)
    (T,10)
};
\end{axis}
\end{tikzpicture}
\caption{Intervention frequency totals across six lectures. 220 category
assignments represent 174 unique interventions.}
\label{fig:intervention_frequencies}
\end{figure}
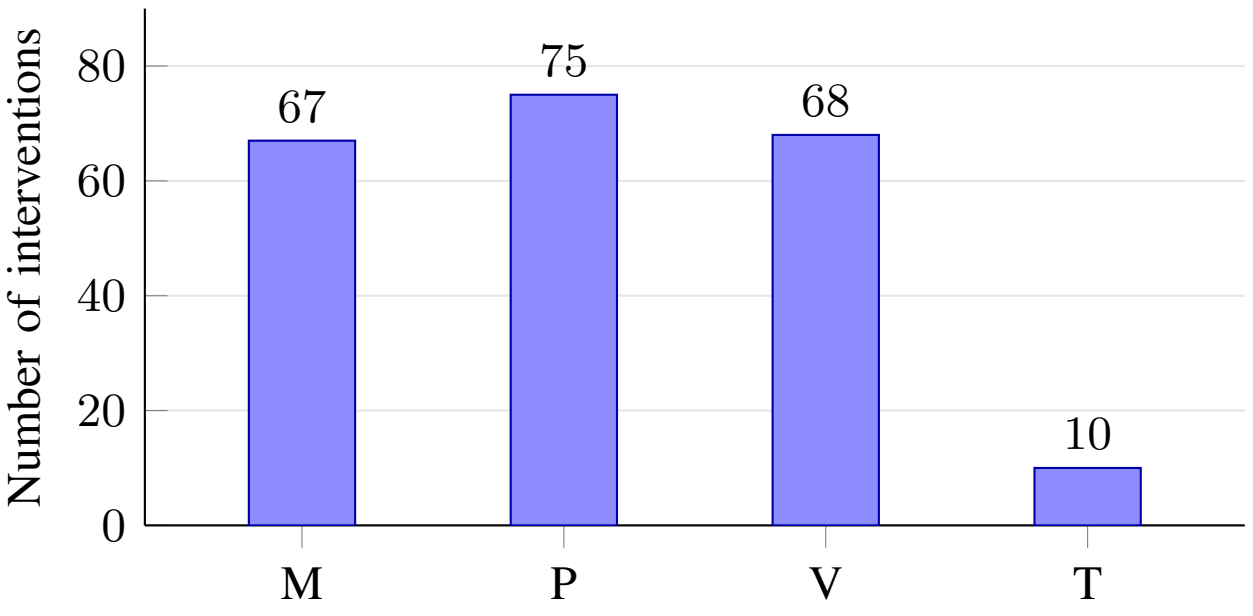

Across the six lectures, 174 unique interventions received
220 category assignments because some revisions served more
than one purpose. Fig.~\ref{fig:intervention_heatmap} shows
category counts by lecture, while
Fig.~\ref{fig:intervention_frequencies} presents overall
category frequencies. 

Pedagogical interventions were most frequent (75; 43.1\% of
unique interventions), followed closely by visual
(68; 39.1\%) and mathematical interventions (67; 38.5\%).
Technical interventions were less frequent (10; 5.7\%).
The comparable frequencies of the three largest categories
show that recorded refinement extended across teaching design,
presentation and mathematical content.

The heatmap in Fig. \ref{fig:intervention_heatmap} shows that the overall pattern was not repeated
in every lecture. Visual changes were more frequent in some
lectures, while mathematical or pedagogical changes were
more frequent in others. The recorded revisions therefore
varied in both number and type across the six lectures.

These findings are consistent with  Das et al.~\cite{das2025educator}.
Their examples include educator revisions to notation,
explanations, formatting and diagrams, corresponding to
several of the intervention types recorded here. The present
study complements their account by classifying and counting
net revisions across six mathematical lectures.

\subsection{Mathematical and Pedagogical Adaptation}

Of the 46 interventions assigned two categories, 45 combined
mathematical and pedagogical purposes. These 45 interventions
accounted for 60.0\% of the 75 pedagogically labeled
interventions. Counting each revision
once, 97 of the 174 interventions (55.7\%) involved mathematics,
pedagogy or both.

This overlap suggests that, within this workflow, the lecturer's
adaptation of mathematical content was closely connected to
decisions about its intended classroom use. The recorded changes
included selecting which answers to display, extending
explanations and controlling the disclosure of material.
Mathematical interventions therefore encompassed teaching
adaptations as well as changes to notation and arguments. These should not be interpreted collectively as corrections
of AI errors.

\section{Applying the Four-Category Framework}

The four categories could guide the review of GenAI-generated
lecture presentations. Lecturers could examine mathematical
content and notation, the suitability of explanations and
activities, the appearance and readability of slides, and
the functionality of the LaTeX source. The framework shown
in Fig.~\ref{fig:tax} brings these aspects
together while allowing a revision to serve more than
one purpose.

Revisions could be made through further GenAI interactions
or direct source editing. Recording their purpose could
help lecturers identify recurring changes and make their
requirements more explicit in subsequent prompts. The
categories provide a framework for review, while individual
decisions are dependent on the material and the lecturer's
teaching approach.

The framework is proposed as a guide for reviewing and
describing interventions. Its usefulness across different
lecturers, subjects and presentation formats remains
to be determined.

\section{Limitations}

The study concerns one lecturer's preparation of six mathematical
lectures. Initial prompts requested conversion of handwritten
notes into LaTeX Beamer presentations without a general prompting
framework or systematic comparison of alternative prompts.
The findings therefore relate to this particular workflow.

Revisions reflect the lecturer's judgment and teaching
preferences. Mathematical changes included both independently
checkable matters, such as calculations, and choices about
notation, explanation and content. They should not be treated
as counts of established errors.

Classification and grouping involved judgement. Pauses and
reveal specifications were counted separately, while the main
content of an added frame was counted once. Frequencies do not
measure effort, severity or educational importance. Comparison
scopes differed between lectures, and Lecture 6 used a
reconstructed initial baseline.

Source-file comparisons capture net changes and exclude
revisions later reversed. No independent assessment of
mathematical correctness, preparation-time comparison or
evaluation of student learning was conducted.
\section{Conclusion}

This paper examined a human-AI workflow for converting
handwritten mathematical notes into Beamer presentations
across six lectures. It identified 174 unique interventions,
with comparable frequencies of pedagogical, visual and
mathematical changes and fewer technical adjustments.

The mathematical-pedagogical overlap connected content
revisions with decisions about classroom use. Preserved
conversations illustrated the lecturer's role in specifying
requirements and questioning output, alongside direct
source editing.

The four-category taxonomy classifies these revisions,
while the proposed framework could guide lecturer review.
Further work could examine their usefulness across
lecturers, subjects and prompting approaches.

\bibliographystyle{IEEEtran}
\bibliography{references}
\thispagestyle{arxivnotice}

\end{document}